\documentclass[letterpaper]{article}
\usepackage{aaai2027}
\usepackage[hyphens]{url}
\usepackage{graphicx}
\usepackage{natbib}
\usepackage{caption}
\usepackage{amsmath}
\usepackage{amssymb}
\usepackage{booktabs}
\usepackage{array}

\title{Private Adapters Can Forget Without Changing: Shared Drift and Private
Repair in Multi-Task PEFT}
\author{
Wanying Dou, Linkai Peng, Zhixiang Wang,\\
Ziliang Hong, Alexander Misharin, Ulas Bagci\corresponding
}
\affiliations{
Feinberg School of Medicine, Northwestern University\\
737 North Michigan Avenue\\
Chicago, IL 60611, USA\\
ulas.bagci@northwestern.edu
}

\begin{document}

\maketitle

\begin{abstract}
Freezing a task-specific adapter does not guarantee unchanged predictions
when shared parameters remain trainable.  In shared--private
parameter-efficient fine-tuning, later tasks can change shared LoRA
parameters and thereby alter an earlier task's predictive distribution.
We call this change \emph{shared drift}.  We study maintenance in systems
where all tasks continue to use the same updated shared state.
Private Functional Maintenance (PFM) stores target inputs and logits after
initial target training.  At each scheduled repair, PFM holds the current
shared state fixed and retunes only the earlier task's existing private
adapter by knowledge distillation (PFM-KD).
In a 36-run TweetEval grid, 30 runs meet the acquisition criterion;
28 of these exhibit persistent harm without maintenance.  Estimated
score gains with PFM are positive in all 28 cases.  In a controlled
mixed-task stream, periodic
PFM reaches 92.51\% QNLI accuracy versus 79.74\% without maintenance.
On held-out examples, PFM brings predictions closer on average to those
made just after initial target training.  Under hard routing, each private
repair leaves non-target outputs unchanged.
\end{abstract}

\begin{links}
\link{Code and technical appendix}{https://github.com/WdouNU/PFM}
\end{links}

\section{Introduction}

Parameter-efficient fine-tuning (PEFT) adapts a frozen pretrained model through
small trainable components; LoRA uses low-rank residuals \citep{hu2022lora}.
MTL-LoRA and CL-LoRA combine shared adaptation parameters with task-specific components
in joint multi-task and visual class-incremental learning, respectively
\citep{yang2025mtllora,he2025cllora}.  Our experimental model adds a hard-routed
private LoRA residual to the shared branch of MTL-LoRA.  Only its designated
task can use that residual.

We study maintenance within an existing shared--private PEFT system in which
all tasks continue to use the same updated shared state.  The goal is to
recover an earlier task's predictor while retaining later shared updates
and leaving other tasks' outputs unchanged during repair.

To reduce forgetting in continual learning \citep{biesialska2020continual},
parameter isolation protects earlier tasks' weights
\citep{wang2023parameterisolation}.  O-LoRA, for example, freezes earlier
adapters and penalizes overlap with their low-rank subspaces
\citep{wang2023olora}.

In a shared--private model, however, later training can change the shared
state on an earlier task's forward path even if its private adapter and head
stay fixed.  We call the resulting change in its predictive distribution
\emph{shared drift}.

Freezing the shared LoRA prevents later tasks from adapting it.
Global rollback undoes shared updates for all tasks.  With snapshots,
earlier tasks can use an older shared state while later tasks use the
current one.

\begin{figure*}[t]
\centering
\includegraphics[width=\textwidth]{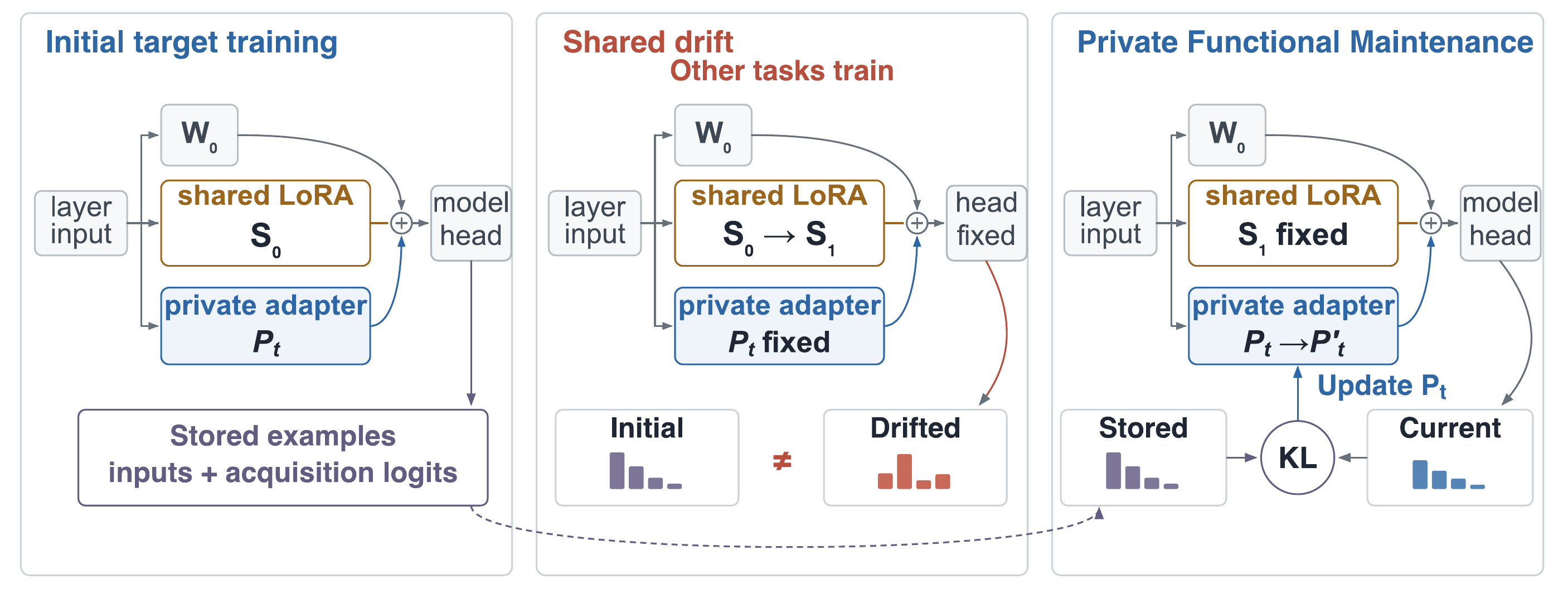}
\caption{Shared drift and private repair at one LoRA projection.  Later tasks
change $S_0$ to $S_1$; PFM retains $S_1$ and retunes only $P_t$ using stored
acquisition outputs.  Only the target reads $P_t$.  The backbone is always
fixed; the target head is fixed after acquisition.}
\label{fig:framework}
\end{figure*}

Private Functional Maintenance (PFM) instead holds the current shared state
fixed during repair and retunes only the target's existing private adapter
to match outputs saved at task acquisition (Figure~\ref{fig:framework}).
Under hard routing, no other task uses this adapter.

PFM turns standard output matching into a task-local maintenance rule for
shared--private PEFT.  This paper makes three contributions.  First, we
distinguish parameter isolation from functional retention and define shared
drift as the change in an earlier task's predictions caused by later updates
to shared parameters.  Second, controlled cross-target and cross-stream
experiments measure how often earlier tasks suffer persistent losses
in the tested streams.  Third, PFM recovers much of the lost target
performance and improves fidelity to the acquisition predictor on held-out
examples.  Under hard routing, each repair updates only the target's
existing private adapter and leaves other tasks' outputs unchanged.

\section{Related Work}

Continual-learning methods can protect earlier tasks during later updates.
Learning without Forgetting uses current-task inputs and old-model
outputs to constrain those updates \citep{li2016lwf}.  DER instead replays
stored examples and their trajectory logits; DER++ adds a supervised replay
term on their labels \citep{buzzega2020der}.  Parameter isolation restricts
which parameters later gradients can update.  Efficient Parameter Isolation allocates a
private prefix and classification head to each task
\citep{wang2023parameterisolation}, while O-LoRA freezes earlier adapters
and encourages each new subspace to be orthogonal to the previous ones
\citep{wang2023olora}.  Shared-component controls also act during later
training.  SAPT aligns the learning and selection of task-specific PEFT blocks
through shared attention, then uses generated pseudo-inputs to preserve earlier
attention weights \citep{zhao2024sapt}.  LiLoRA penalizes changes to a shared
basis matrix during continual visual instruction tuning
\citep{che2026lilora}.  These methods constrain future updates, whereas
PFM addresses their effects on earlier predictions.

An adapter may stop behaving as before when other parameters in its forward
path change.  Related representation-drift work compensates class prototypes
after feature updates \citep{yu2020semanticdrift}, or constrains new embeddings
through a fixed old classifier to preserve compatibility with stored features
\citep{shen2020backwardcompatible}.  PortLLM applies an existing personalization patch directly to a base
model changed by continued pretraining, without further task adaptation
\citep{khan2025portllm}.  ReLoRA studies adapter backward compatibility:
it initializes an adapter from the old
adapter and the base-model update, then fine-tunes it with scheduled
regularization \citep{xu2026relora}.  Kaushik et al.'s \emph{Share} keeps the
base model fixed, evolves a shared low-rank subspace, and analytically
recomputes task coefficients after updating that subspace
\citep{kaushik2026share}.  We also keep the base model fixed.  After later
tasks update the shared LoRA, PFM uses standard KD on stored acquisition
outputs to retune the earlier task's existing private adapter.

\section{Method}
\label{sec:method}

\paragraph{Shared drift and repair objective.}
At acquisition, task $t$ uses shared LoRA state $S_0$ and
private adapter $P_t$.  Other-task training can change the shared state to
$S_1$ without updating $P_t$.  Repair retunes $P_t$
around $S_1$ without reversing that shared update
(Figure~\ref{fig:framework}).

Write $P_t(\cdot;\theta_t^p)$ for the target-private LoRA residual, with
$\theta_t^p=[\operatorname{vec}(A_t^p);
\operatorname{vec}(B_t^p)]$ collecting its factors.  The function
$f_t(x;S,\theta_t^p)$ returns class logits or, at supervised answer-token
positions, vocabulary logits.  We omit routing, mixing, and head parameters
from its arguments.  Applying softmax $\sigma$ gives the predictive
distribution.  Holding the target's private adapter, router row, mixing
matrices, and head fixed, we compare
$\sigma(f_t(x;S_0,\theta_t^p))$ and
$\sigma(f_t(x;S_1,\theta_t^p))$.  If these distributions differ, we call
the change \emph{shared drift}.  A shared update need not change the
distribution.  Drift is \emph{harmful} when it lowers held-out task
performance.  In the TweetEval grid, we assess \emph{persistent harm}
using the size of the score drop, its uncertainty, and its persistence
across checkpoints.  These criteria tell us whether a task suffered a
sustained loss, not whether shared factors alone caused it.

\paragraph{Shared and task-specific LoRA paths.}
At each adapted projection, task $t$ reads a shared LoRA residual and,
when enabled, its own private residual.  The shared branch follows MTL-LoRA
\citep{yang2025mtllora}; our experimental model adds the private LoRA
residual that PFM later retunes.  Softmax weights mix the shared $B$ experts,
whereas hard routing restricts each private adapter to its designated task.
This exclusivity does not require every task to use a private adapter.
With both branches enabled, the projection takes the following form
(layer indices and training-time dropout omitted):
\begin{equation}
\begin{aligned}
\pi_t &= \operatorname{softmax}(a_t/\tau),\\
h_t' &= W_0x+
c^s\left(\sum_{e=1}^{E}\pi_{t,e}B_e^s\right)\Lambda_t A^s x
+ \gamma c^p B_t^pA_t^p x .
\end{aligned}
\label{eq:main_substrate}
\end{equation}
The middle term is the shared residual.  During other-task training, the
shared factors that may change are
$S=\{A^s,\{B_e^s\}_{e=1}^{E}\}$.  The weights $\pi_t$, obtained from task
$t$'s learned router-logit row $a_t$, form a task-specific mixture of the
$E$ shared $B$ experts, and $\Lambda_t$ mixes their rank coordinates.
With shared updates enabled, AdamW includes the joint router
(Supplement, \emph{Target-specific state}).  The final term is the optional
private residual with parameters $\theta_t^p$.  The scales $c^s,c^p,\gamma$ and router
temperature $\tau$ are fixed; their values are specified in the supplement.

\paragraph{Private functional maintenance.}
PFM uses scheduled private-adapter updates to recover acquisition outputs.
Immediately after target acquisition and before any
other-task update, we store $m$ target training examples, their labels, and
their raw output logits:
$\mathcal{M}_t=\{(x_i,y_i,z_i^0)\}_{i=1}^m$, where
$z_i^0=f_t(x_i;S_0,\theta_t^p)$.  Here $y_i$ is a class label or the
supervised answer-token sequence.  PFM-KD has no label loss.  The TweetEval
grid uses labels for sampling; WinoGrande uses gold answer prefixes.

When maintenance runs after the shared LoRA state has changed to $S_1$, PFM
keeps $W_0$, $S_1$, all heads, and all router and mixing parameters
$\{a_u,\Lambda_u\}_u$ frozen.  Every non-target adapter also remains frozen.
PFM initializes the updated parameter set $\theta_t^{p\prime}$ from the latest
target factors and updates only this set; the optimized factors replace those
in the existing $P_t$ rather than creating another adapter.  On each stored
input, PFM-KD penalizes the discrepancy between the current predictive
distribution and the saved one.  Let
$p_i^0=\sigma(z_i^0/T)$ and
$p_i(\theta)=\sigma(f_t(x_i;S_1,\theta)/T)$.  Then
\begin{equation}
\mathcal{L}_{\mathrm{KD}}(\theta_t^{p\prime})=
\frac{T^2}{m}\sum_{i=1}^{m}D_{\mathrm{KL}}\!\left(
p_i^0\,\|\,p_i(\theta_t^{p\prime})\right).
\label{eq:pfm}
\end{equation}
The $T^2$ factor follows standard distillation scaling
\citep{hinton2015distilling}.  Eq.~\ref{eq:pfm} averages over all $m$
stored examples (see Supplement, Eq.~2 for the population objective).
Each optimizer step estimates this gradient on a minibatch drawn from
$\mathcal{M}_t$.

Maintenance runs while the target is absent from main training.  At each
event, $S_1$ denotes the current shared state.  Main training can change
that state between events, but the teacher logits remain those saved at
acquisition.  Saving logits avoids retaining
the acquisition checkpoint, but maintenance requires stored inputs and
additional optimization.

PFM-label instead uses cross-entropy on the labels in the same memory, while
PFM-KD+label averages that loss with $\mathcal{L}_{\mathrm{KD}}$.  Sequence
losses average supervised positions.  Unless stated otherwise, PFM denotes
private-only PFM-KD; all-PEFT variants are objective-matched controls.

\paragraph{Local repair intuition.}
Softmax depends only on logit differences.  With the updated shared
state fixed, small changes to low-rank private factors across layers may
jointly restore those differences on target inputs.  To first order,
the achievable changes lie in the column space of the centered-logit Jacobian
with respect to the private factors (Supplement, Eq.~5).
We do not measure how closely the required correction aligns with this
space.

\paragraph{Structural locality.}
Under hard routing, task $u\ne t$ does not read the updated factors
$\theta_t^p$.  PFM freezes every parameter on $u$'s path, so its logits satisfy
$f_u^+(x)=f_u^-(x)$ for every input $x$, where $-$ and $+$ denote immediately
before and after maintenance.  The observed zero changes are consistent
with this structural guarantee.  It applies to each private repair,
not to subsequent shared-LoRA training.

\section{Experimental Setup}

\paragraph{Evaluation design.}
We use QNLI for controlled shared-update and replay comparisons, TweetEval for cross-target
recurrence, Emotion interventions, and cumulative maintenance, and WinoGrande
for Token-KD+CE replay.  The Llama single-target studies first train the
target for 2,048 optimizer steps and retain the final state as the
\emph{acquisition checkpoint}, without validation-based stopping or checkpoint
selection.  We then train on the other tasks for 2,048 steps, withholding
the target from main training and applying maintenance where specified.

For QNLI \citep{wang2019glue,rajpurkar2016squad}, the later stream samples seven
selected GLUE tasks by training-loader size, with four microbatches per
optimizer step and square-root inverse-size task-loss weights.  MNLI and QQP
receive 89.81\% of the draws; CoLA, MRPC, RTE, and STS-B together receive
2.58\%.  Later-task means weight the seven tasks equally.  Evaluation uses
fixed random subsets of at most 2,048 validation examples per task.

The TweetEval grid rotates Emotion, Hate, Irony, Offensive, Sentiment, and
Stance through the target role \citep{barbieri2020tweeteval}.  Six targets,
seeds 42--44, and uniform or training-loader-proportional sampling over the
other five tasks give 36 combinations.  A combination qualifies if, on both
train-only folds, target training improves the official metric by at least
0.05 (five reported points) and lowers mean label NLL by at least 0.05 nats.
We assess persistent harm in the no-maintenance arm of eligible runs.
The drop from acquisition must be at least three points at the endpoint
(paired 95\% row-bootstrap interval above zero) and at least two points at each
of the last two checkpoints.

We use Emotion for checkpoint swaps and fidelity tests.  For WinoGrande
\citep{sakaguchi2020winogrande}, we sample seven reasoning tasks proportionally
and evaluate endpoints on all 1,267 validation examples (Supplement, Table~42).

The cumulative evaluations in Table~\ref{tab:cumulative-extensions} train
one task at a time for 2,048 steps per task on six-task TweetEval or GLUE
and 512 steps per task on their twelve-task concatenation.  Each stage
ends after the prescribed number of steps, without validation-based
checkpoint selection.  For the two six-task settings in this table, we
choose the uniform Independent LoRA rank that most closely matches the
shared system's total adapter and head parameter count.  We match
main-training exposure, not compute or total memory.

\paragraph{Comparisons and measures.}
We evaluate target utility, fidelity to the acquisition predictor on unstored
examples, and non-target locality.

Later-task training in Tables~\ref{tab:freeze-repair}
and~\ref{tab:same-checkpoint-rules} enables only QNLI's private LoRA.
In Table~\ref{tab:freeze-repair}, Freeze holds the shared LoRA and the
entire router fixed.  Table~\ref{tab:same-checkpoint-rules}(a)
varies where matched KD updates act.  Panel (b) compares complete training
rules: scheduled maintenance and online replay.  DER matches stored logits
with MSE; DER++ adds label replay \citep{buzzega2020der}.
For system-level comparisons, Independent LoRA gives each task its own
adapter on one frozen backbone, while O-LoRA uses an orthogonality
penalty.

We count shared and private adapter parameters and all task heads.
PFM also generates teacher logits, stores them with inputs, and runs
repair updates.  At equal update counts, backward computation and
optimizer memory can still vary with the update scope.

Unless specified otherwise, fidelity uses temperature-2
$D_{\mathrm{KL}}(p_{\mathrm{acq}}\|p_{\mathrm{current}})$ and top-1
agreement on unstored examples.  Immediate output comparisons verify
structural locality in the implementation; endpoint changes include later
training.  Cumulative scores are 100 times the unweighted mean of the
final task-native metrics.  We report three-seed means unless noted.  The
supplement details splits, metrics, per-seed results, and uncertainty.

\paragraph{Models and optimization.}
Our default model uses a frozen Llama-2-7B backbone
\citep{touvron2023llama2} with LoRA in the query, key, value, and output
projections \citep{hu2022lora}.  The shared branch has two $B$ experts.
The default shared/private ranks are $4/1$ for QNLI, TweetEval, and
cumulative evaluations and $5/1$ for WinoGrande.  The
supplement reports a shared-freeze control matching the published MTL-LoRA
parameterization and a Llama-3.1-8B replication
\citep{grattafiori2024llama3}.
It also details task heads, answer-token scoring, and the plain
shared/private LoRA replication on BERT-base \citep{devlin2019bert}.

By default, PFM stores 256 training examples per task, runs every 64
subsequent-task steps, and uses temperature $T=2$.  In the Llama studies,
maintenance uses AdamW with a constant learning rate of $6{\times}10^{-5}$
and gradient norm clipping at 1.0.  The effective maintenance batch
in single-target runs is 32 examples for QNLI and eight for TweetEval
and WinoGrande.
Unless otherwise noted, we use seeds 42--44 for QNLI and TweetEval.
For WinoGrande, we average over the three seeds that meet the acquisition
criterion.  The supplement lists all attempted seeds, the qualification
rule, and the optimization settings.

\section{Results}

\subsection{Shared Drift and Private Repair}

In the no-maintenance baseline, later training changes the shared LoRA
from $S_0$ to $S_1$.  At the endpoint, QNLI's task-specific parameters
match their acquisition values.
Table~\ref{tab:freeze-repair} measures the target drop,
private recovery, and later-task outcomes under four conditions.

\begin{table}[!ht]
\centering
\small
\setlength{\tabcolsep}{1.6pt}
\begin{tabular}{@{}llrr@{}}
\toprule
Shared-state policy & Target repair & QNLI & Later mean \\
\midrule
Evolve $S_0\!\to\!S_1$ & No maint. & $79.74{\pm}2.12$ & $74.22{\pm}0.45$ \\
Freeze $S_0$ + router & No maint. & $93.73{\pm}0.07$ & $48.45{\pm}1.78$ \\
Global rollback to $S_0$ & No maint. & $93.73{\pm}0.07$ & $36.03{\pm}2.17$ \\
Evolve $S_0\!\to\!S_1$ & PFM-KD & $92.51{\pm}0.28$ & $74.22{\pm}0.45$ \\
\bottomrule
\end{tabular}
\caption{QNLI shared-state trade-off (three-seed mean ${\pm}$ sample SD,
computed before rounding).  $S_0$
follows QNLI training and $S_1$ follows later-task training; Later mean averages
seven subsequent GLUE tasks.  Under Freeze, later tasks train only their
mixing matrices and heads.  Global rollback replaces only the shared LoRA
with $S_0$ after training.  PFM-KD updates only QNLI's private adapter
32 times, once every 64 later-task steps, while retaining the evolving
shared state.}
\label{tab:freeze-repair}
\end{table}

On this mixed stream, letting the shared state evolve without maintenance
gives a later-task mean of 74.22, but QNLI accuracy falls from 93.73 to
79.74.  Relative to this baseline, Freeze lowers the later-task mean by
25.77 points and global rollback by 38.19.  Freeze preserves QNLI accuracy,
whereas rollback recovers it after training.  PFM instead recovers
QNLI accuracy to 92.51 while retaining $S_1$ and the 74.22 later-task mean.

We compared Independent LoRA and the shared system on the same mixed
stream (model seeds 42 and 43, data seed 42).  Independent uses rank 1
for MNLI and QQP and rank 2 for the other six tasks.  It has 14.75M
non-backbone parameters versus 14.76M for the shared system, including
its inactive later-task adapters.  PFM also stores 256 QNLI examples
and their acquisition logits.

Independent retains higher QNLI
accuracy (93.73\% vs.\ 92.36\% with PFM-KD), but the shared system has
a higher later-task mean (74.00 vs.\ 63.30).

The shared system leads on MRPC, RTE, and STS-B, which account for
only 121 of 8,192 microbatches but contribute three of seven equally
weighted scores.  Independent leads on the other four tasks, including
CoLA (90 microbatches).  This comparison does not isolate the effect
of exposure (Supplement, Tables~1, 27--28).  PFM preserves the
later-task scores already attained without maintenance while repairing
QNLI.

In the single-target Emotion study, we swapped the shared weights of the
acquisition and degraded checkpoints.  Each reproduced the other's validation score.
Inserting only the repaired private adapter into the degraded checkpoint
reproduces the PFM-KD logits.  These checks hold across all three seeds.
On 374 validation examples, mean macro-F1 falls from 78.78 at acquisition
to 62.69 without maintenance.  PFM-KD recovers 94.7\% of the mean drop,
reaching 77.92 (Supplement, Table~5).

The QNLI trade-off persists in the published MTL-LoRA architecture
without a separate private residual.  Unlike Freeze in
Table~\ref{tab:freeze-repair}, this control freezes only the shared $A/B$
factors, leaving the later tasks' router rows trainable.  Allowing the
shared factors to adapt lowers QNLI validation accuracy from 93.99\% to 70.69\%
but raises the later-task mean from 58.04 to 79.17 (Supplement, Table~6).

We also test plain shared/private LoRA on BERT-base without expert mixing.
The no-op control performs the same maintenance forward and backward
passes as PFM-KD but skips the optimizer step.  On a fixed
1,024-example AGNews test subset, PFM-KD improves mean accuracy over
no-op by 10.45 points (75.68\% to 86.13\%) when later tasks update the
shared LoRA, but by only 0.13 points (89.26\% to 89.39\%) when it is
frozen (Supplement, Tables~7--8).

\subsection{Persistent Harm Across Targets and Streams}

\begin{figure}[!b]
\centering
\includegraphics[width=\columnwidth]{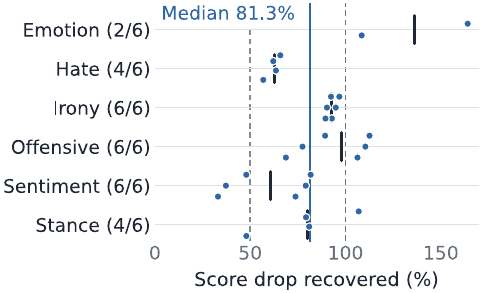}
\caption{Held-out score recovery for 28 persistent-harm TweetEval runs.  Each
point is one target--seed--sampling-rule run.  Labels count persistent-harm
cases among all six planned runs per target (three seeds, two sampling rules);
this denominator includes runs that fail the acquisition criterion.
Dark bars give target medians.  Reference lines mark 50\%, the overall
median, and complete recovery; values above 100\% exceed the acquisition score.}
\label{fig:tweeteval-recovery-fraction}
\end{figure}

Of 36 prespecified TweetEval runs (six targets, three seeds, two sampling
rules), 30 meet the train-fold improvement criterion relative to their
pre-acquisition performance (Supplement).
Without maintenance, all 30 finish below their acquisition scores.
Persistent harm occurs in 28 runs, spanning all six targets and 14 of 15
eligible runs under each sampling rule.  In QNLI and the single-target
Emotion study (seeds 42--44), checkpoint comparisons verify identical target
routing and mixing at acquisition and at the endpoint.  The TweetEval grid
records unchanged target-private factors in all 36 no-maintenance arms
but lacks endpoint router values.  It therefore cannot isolate the effects
of changes in shared $A/B$ from those of possible routing changes.

For the 28 persistent-harm cases, we normalize recovery in
combination \(c\) by its own drop:
\[
\mathrm{Recovery}_c
=
100 \times
\frac{M_c^{\mathrm{PFM}}-M_c^{\mathrm{none}}}
     {M_c^{\mathrm{acq}}-M_c^{\mathrm{none}}},
\]
where \(M_c\) is the target score; every denominator in this subset is at least
three metric points.  Estimated recovery is positive in all 28 cases
(Figure~\ref{fig:tweeteval-recovery-fraction}).  Median recovery is 81.3\%;
mean recovery is 82.5\%, with a target-cluster bootstrap 95\% interval of
$[67.7, 99.3]$.  Recovery spans targets and sampling rules.

In a separate QNLI comparison, we varied which tasks came next.
For each seed, both streams started from the same acquisition
checkpoint and ran for 2,048 steps.  Without maintenance, QNLI
accuracy fell more after MNLI and RTE than after CoLA, QQP, and
SST-2 in all three seeds (mean drops of 17.63 vs.\ 11.43 points).
PFM recovered 15.77 and 10.90 points, respectively
(Supplement, Table~12).

\begin{figure}[!t]
\centering
\includegraphics[width=\columnwidth]{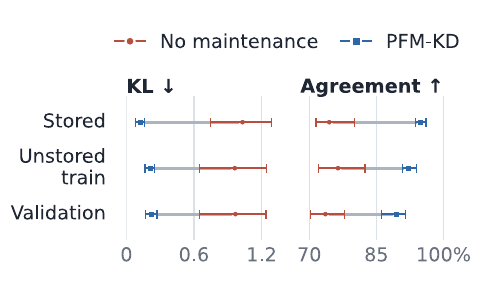}
\caption{PFM-KD lowers KL and raises agreement on stored and unstored
Emotion examples.  Points are three-seed means; whiskers span the minimum
and maximum.  KL is the forward divergence from the acquisition predictor
at $T=2$, without the $T^2$ multiplier.}
\label{fig:function-restoration}
\end{figure}

\noindent
\begin{minipage}{\columnwidth}
\subsection{PFM Recovers Earlier Predictions Beyond Stored Examples}

PFM is designed to recover the target's earlier predictor, not merely its task
score.  We test whether outputs on examples excluded from maintenance
move back toward the acquisition checkpoint.  PFM recovers most of the
QNLI drop (Table~\ref{tab:freeze-repair}), and Emotion test macro-F1 rises
from 67.81 to 82.16, near its acquisition score of 82.22.
\end{minipage}

Figure~\ref{fig:function-restoration} shows how closely the no-maintenance and
PFM-KD models match the acquisition predictor on Emotion.  We evaluate fidelity
on 256 stored examples, 512 training examples excluded from memory,
and 374 validation examples.  KL measures the difference between full
class-probability distributions, while top-1 agreement measures whether the
predicted class is unchanged; its complement is a multiclass analogue of
prediction churn \citep{milanifard2016churn}.  On the validation set, PFM-KD
lowers mean KL from 0.968 to 0.225 and raises agreement from 73.62\% to 89.48\%.
Both measures also improve in every seed on training examples excluded from
memory.  Recovery extends beyond stored examples but is not uniform.
On the full Emotion test set, KL decreases on 57.4\% of examples, while mean
KL increases in the two quartiles with the least drift (Supplement, Table~21).

PFM-label, matched on 256 examples and 32 updates, reaches 81.61
test macro-F1 versus 82.16 for PFM-KD, with lower validation KL (0.209 versus
0.225) and equal mean agreement (89.48\%; Supplement, Table~14).
KD is the default because its loss directly matches the acquisition predictor's
output distribution without a label loss.  These results
support label-based repair; they establish neither the necessity
of stored logits nor a general fidelity advantage for KD.

PFM-KD improves both fidelity measures in all 30 eligible TweetEval grid runs
(untempered KL and agreement; Supplement, Table~10).  Score-gain point
estimates are positive in 29 of the 30 eligible runs, and paired 95\% gain
intervals exclude zero in 28.
Task utility and fidelity need not move together.

\begin{table}[!t]
\centering
\small
\setlength{\tabcolsep}{2.5pt}
\begin{tabular}{@{}lrrr@{}}
\multicolumn{4}{@{}l}{\textit{(a) Scheduled KD with 1.05M updated parameters}} \\
\toprule
& Target & \multicolumn{2}{c}{Non-target endpoint $\Delta$} \\
\cmidrule(l){3-4}
KD update scope & QNLI $\uparrow$ & Mean $\uparrow$ & Worst $\uparrow$ \\
\midrule
Private $A/B$ & 92.51 & 0.00 & 0.00 \\
Shared $A$ subset & 92.17 & $-3.08$ & $-15.52$ \\
\bottomrule
\end{tabular}
\vspace{3pt}

\setlength{\tabcolsep}{2pt}
\begin{tabular}{@{}llrrrrr@{}}
\multicolumn{7}{@{}l}{\textit{(b) Replay and scheduled maintenance}} \\
\toprule
& & \multicolumn{3}{c}{Target} & \multicolumn{2}{c}{Non-target $\Delta$} \\
\cmidrule(lr){3-5}\cmidrule(l){6-7}
Method & \shortstack{Auxiliary\\scope} & QNLI $\uparrow$ &
\shortstack{Val.\\KL $\downarrow$} & \shortstack{Agree.\\(\%) $\uparrow$} & Mean $\uparrow$ & Worst $\uparrow$ \\
\midrule
DER++ & All PEFT & 92.76 & 0.0235 & 95.31 & $-1.41$ & $-8.84$ \\
DER++ & Private $A/B$ & 91.31 & 0.0426 & 93.60 & $-1.14$ & $-7.29$ \\
\addlinespace[2pt]
DER & All PEFT & 92.71 & 0.0215 & 95.39 & $-0.90$ & $-5.51$ \\
DER & Private $A/B$ & 91.36 & 0.0420 & 93.72 & $-0.51$ & $-4.48$ \\
\addlinespace[2pt]
\shortstack[l]{PFM-KD\\+label} & Private $A/B$ & 92.61 & 0.0254 & 95.30 & 0.00 & 0.00 \\
PFM-KD & Private $A/B$ & 92.51 & 0.0244 & 95.36 & 0.00 & 0.00 \\
\bottomrule
\end{tabular}
\caption{Three-seed QNLI comparisons.  Within each seed, all runs start
from the same acquisition checkpoint.  (a) Each arm updates 1.05M parameters
with the same KD loss, 256 stored examples with logits, and 32 post-step
updates at 64-step intervals.  (b) Each DER or DER++ pair varies the scope
of replay gradients; comparisons with scheduled PFM evaluate complete
training rules.  Validation KL ($T=2$) and agreement use the acquisition
predictor as reference.  Non-target endpoint changes are relative to paired no
maintenance.  Mean averages seven tasks then seeds; Worst averages each
seed's minimum task change.}
\label{tab:same-checkpoint-rules}
\end{table}

\noindent
\begin{minipage}{\columnwidth}
\subsection{PFM Avoids Direct Non-Target Changes}

In Table~\ref{tab:same-checkpoint-rules}(a), private $A/B$ updates and
updates to a matched subset of shared $A$ yield similar QNLI recovery:
final scores differ by 0.34 points.  The subsets differ in layer coverage
and factor type.  With shared-$A$ repair, final RTE accuracy averages
15.52 points below the paired no-maintenance baseline.  Each private
maintenance update leaves non-target logits unchanged because no other
task reads the updated factors.
\end{minipage}

This guarantee concerns individual repairs.  At the end of training,
we also verified that both private PFM variants in
Table~\ref{tab:same-checkpoint-rules}(b) matched the final scores of
paired no-maintenance runs on all seven non-target tasks.
Replay changes the training trajectory.  Taking the minimum over
seven tasks can amplify random differences, so the worst-task changes do
not isolate the direct effect of replay.

In the replay rows, ``Private $A/B$'' restricts replay gradients only; the
main loss still updates shared parameters.  Clipping both gradients together
allows private replay to alter shared-gradient scaling.  PFM instead takes
a separate private step after the main update, using its own optimizer
and an independent random generator for sampling stored examples.

On the QNLI mixed stream, PFM achieves higher target and mean later-task
scores than O-LoRA, but requires stored examples whereas O-LoRA stores
none (Supplement, Table~27).

\subsection{PFM Extends Across Task Orders and Longer Sequences}

At each stage's end, default PFM stores 256 training examples from the
new task and their acquisition logits.  These logits remain fixed.
Every 64 main steps, we update each earlier task's private adapter once
using KD on eight of its stored examples.  Each task retains its own
sampler and AdamW state across repairs.  We restore the global random
number generator states after each repair.

TweetEval uses canonical, reversed, and one fixed random order; GLUE and
the twelve-task stream each use one order.  All five sequences use seeds
42--44 and task-indexed initialization of private adapters and heads.
Paired PFM and no-maintenance runs share initial weights and
main-training batches.  At every stage boundary, hashes of the shared,
router, and current-task parameters match across runs.
PFM improves the final mean
over no maintenance in all 15 sequence--seed pairs
(Table~\ref{tab:cumulative-extensions}; Supplement, Tables~31, 39--40).

\begin{table}[!ht]
\centering
\small
\setlength{\tabcolsep}{2.5pt}
\begin{tabular}{@{}lrrrr@{}}
\toprule
Stream & \shortstack{Steps/\\task} & No maint. & PFM & Independent \\
\midrule
TweetEval (3 orders) & 2,048 & 71.72 & 79.40 & 80.79 \\
GLUE (6 tasks) & 2,048 & 81.12 & 84.76 & 85.26 \\
12-task mixed & 512 & 58.19 & 78.93 & --- \\
\bottomrule
\end{tabular}
\caption{Cumulative maintenance with default periodic PFM.  Scores average
the tasks' native metrics with equal weights.  Each order has three
seeds; TweetEval aggregates nine runs.  Mixed means six TweetEval tasks
followed by six GLUE tasks.  Independent uses the same number of main-training
steps per task; --- means not run.}
\label{tab:cumulative-extensions}
\end{table}

On TweetEval, PFM helped most in the fixed random order, which had
the lowest score without maintenance.  The mean gain across three
seeds was 11.15 points in that order, compared with 5.60 in the
canonical order and 6.28 in reverse.  The range of final means across
these three orders narrowed from 5.57 points without maintenance
to 0.57 with PFM (Supplement, Table~31).

Could one task account for the gain in each setting?  In a post hoc
check, we omitted each task in turn from the final mean, leaving training
unchanged.  The smallest mean gains over no maintenance were 4.89 points
on TweetEval without Irony, 1.79 on GLUE without CoLA, and 17.36 on the
twelve-task stream without Stance.  In every sequence--seed pair, the
gain remained positive whichever task we omitted.

Unlike the mixed QNLI stream, these sequences give each task a separate,
fixed-length stage.  At equal main-training exposure, Independent LoRA
scores higher on average than periodic PFM on both TweetEval and GLUE
without the extra repair updates.
On TweetEval, the shared system and Independent use 12.66M and
12.65M adapter and head parameters, respectively.  We also gave
Independent the GPU time PFM spent on main training, teacher
generation, and repair at each stage.  Independent then averaged
80.44 versus 79.40 for PFM across the nine order--seed pairs.  GPU sharing
can affect timings, so matching time does not ensure equal compute
(Supplement, Table~31).

\paragraph{Acquisition and retention.}
To trace the equal-exposure gap on TweetEval, we measured each task's score at
the end of its own training stage.  At 2,048 steps per task, the shared
model averaged 80.30 at acquisition across the nine order--seed pairs,
0.50 points below Independent.  Independent retained its acquisition
scores, whereas the shared model lost a further 0.90 points on average
despite maintenance.  Together these differences account for the
1.40-point final gap, calculated before rounding.

At 512 steps per task in the canonical order, the same shared architecture
led at acquisition (80.55 vs.\ 80.25 across three seeds).  Its mean then
fell by 2.63 points to 77.92, leaving it 2.33 points below Independent.
Here the gap in mean scores arose after acquisition
(Supplement, Tables~31--32).

\paragraph{Repair timing and buffer size.}
On QNLI with 256 stored examples, spreading 32 repair updates across
4, 8, or 32 events rather than applying them all at the end raises mean
retention AUC from 85.30 to 90.81--92.11.  We integrate accuracy over
later-task steps by the trapezoidal rule at steps 0, 256, 512, 1,024,
and 2,048, then divide by 2,048.  Mean final
accuracy varies by only 0.39 percentage points across schedules
(92.45\%--92.84\%; Supplement, Table~41).
In a separate QNLI study, we vary the buffer size while applying one
repair update every 32 steps (64 updates in total).  Mean validation
accuracy is similar at 256 and 1,024 stored examples (93.07\% and 92.97\%).
The larger buffer lowers validation KL from 0.0160 to 0.0119 and raises
agreement with the acquisition predictor from 96.24\% to 96.92\%
(Supplement, Tables~17--18).  See the supplement for full-data supervision
(Table~16), rank allocation (Tables~19--20), and head repair (Tables~37--38).

On canonical TweetEval (shared/private ranks $2/1$, 512 steps per task), moving all 120
updates to the end preserved task quotas and raised the three-seed mean
from 78.07 to 78.60, but left tasks unmaintained during training.
With extra compute, 480 and 960 terminal updates yielded 79.64 and
79.68 versus 79.44 for Independent at similar parameter counts and equal
main-training exposure (exploratory; Supplement, Tables~33--36).
In a separate timing study (seeds 43 and 44), PFM with 480 terminal
updates averaged 0.23 points below time-budgeted Independent (Supplement, p.~24).

\paragraph{Cumulative maintenance cost.}
At stage $k$, default PFM repairs each of the $k-1$ earlier tasks every
$I$ main steps.  Over $K$ tasks of $L$ steps each, this gives
\[
U=\left\lfloor\frac{L}{I}\right\rfloor\frac{K(K-1)}{2}.
\]
With $m$ examples per task, PFM stores $mK$ examples in total.
For fixed $m$, $L$, and $I$, this count grows linearly with $K$ while
$U$ grows quadratically.  At 512 steps per task and $I=64$, default PFM
stores 3,072 examples with logits and performs 528 repair updates
across twelve tasks.

In the same twelve-task stream, we limit storage and updates to the
default budget for six tasks at 512 steps each: $6\times256=1{,}536$
examples and $8\times15=120$ updates.  Capped PFM stores 128 examples
per task.  We retain all $11\times8=88$ maintenance points, eight in
each stage after the first.  We allocate one or two updates per point,
totaling $\lfloor120j/88\rfloor$ after the first $j$ points.  A round-robin
pointer selects among earlier tasks and persists across stages.

The two limits together reduce the final mean from 78.93 to 65.27,
compared with 58.19 without maintenance.  The stored token IDs,
attention masks, labels, and teacher logits occupy 6.05\,MiB by default
and 3.03\,MiB under the cap.  These figures exclude model parameters,
optimizer states, audit caches, and the full tokenized dataset.
Fewer stored examples and updates need not yield proportional savings
in runtime or total memory (Supplement, Table~40).

\section{Discussion and Limitations}

PFM improved retention within the shared system without reversing
later shared updates.  Whether to share parameters in the first place
is a separate question.  At equal main-training exposure, Independent
LoRA achieved higher mean scores than periodic PFM in both six-task
settings in Table~\ref{tab:cumulative-extensions}.

Our comparisons do not isolate the effect of private rank on repair.
Capacity and branch scaling vary together.  At $2/2$ and $1/4$, unlike
the default $4/1$, private routing also differs between the no-maintenance
and PFM/Freeze arms.

To test routing overlap, we transplant later shared weights into the
acquisition model.  For QNLI, SST-2, and MRPC, we split each task's
overlap weight equally between the other two private adapters.  After 32
updates to QNLI's adapter alone, the two-seed mean KL from the acquisition
predictor falls by 80.5\% at 5\% overlap and 84.8\% at 10\% overlap.
We use untempered predictions under the same routing for both models.
QNLI accuracy already exceeds its acquisition value before repair;
it then rises in one seed and falls in the other.
Only at zero overlap do SST-2 and MRPC logits remain unchanged.
In all four nonzero-overlap branches, both tasks' logits change without
a drop in SST-2 accuracy or MRPC F1.  Our invariance guarantee requires
exclusive private paths.  This is a stress test, not end-to-end soft routing
(Supplement, Tables~23--24).

Output fidelity and task utility need not improve together.  In a post hoc
analysis of TweetEval at 2,048 steps per task
(Table~\ref{tab:cumulative-extensions}), we examined the first five
tasks at the end of each run (three orders, three seeds each).
Compared with no maintenance, PFM increased top-1 agreement with the
acquisition predictor at all 45 endpoints and reduced KL at 44.
Without maintenance, 41 task scores fell below their acquisition values
and four rose by 0.08--0.83 points.  PFM raised scores relative to no
maintenance in all 41 cases of decline and in one of the four cases
of improvement.  In the other three, scores fell below acquisition
despite better fidelity on both measures.  Scheduled repair could
therefore suppress beneficial backward transfer, although these small
gains at correlated endpoints may reflect sampling variation.

A selective policy should weigh utility and fidelity when deciding
whether to restore earlier predictions.  PFM specifies how to repair a task;
its fixed schedule does not detect harm.  Our streams show that harm recurs,
not how often it occurs in deployment.  Testing when to intervene requires
both beneficial and harmful shared updates.

\section{Conclusion}

A task's private adapter can stay fixed while shared LoRA updates change its
predictions.  Controlled streams quantify persistent harm across tasks;
checkpoint swaps verify the intended parameter boundaries.  PFM uses stored
logits to retune the affected private adapter, recovering held-out
performance without undoing later shared updates.
Under hard routing, each repair leaves other tasks' outputs unchanged.
Retention depends on every trainable component a task uses, not only
its private adapter.

\section*{Acknowledgments}
The authors used OpenAI Codex to assist with experimental design, code
development, analysis of experimental results, and manuscript preparation.
The authors take full responsibility for the accuracy and integrity of the work.

\bibliography{references}

\end{document}